\documentclass{midl}

\usepackage{booktabs}
\usepackage{gensymb}
\usepackage{multirow}
\usepackage{adjustbox}

\newcommand{\fitwidth}[1]{\adjustbox{max width=\textwidth}{#1}}
\newcommand{\fitpage}[1]{\adjustbox{max width=\textwidth,max totalheight=0.75\textheight}{#1}}

\jmlrvolume{}
\jmlryear{2027}
\jmlrworkshop{}

\title[Med-SeNaTra]{Med-SeNaTra: Content-Adaptive Grouping for Generalizable Medical Image Segmentation}

\midlauthor{\Name{Luca Drole\nametag{$^{1,2,3,4}$}} \Email{luca.drole@tum.de}\\
\addr $^{1}$ Institute of Machine Learning in Biomedical Imaging, Helmholtz Munich, Germany\\
\addr $^{2}$ Munich Center for Machine Learning (MCML), Germany\\
\addr $^{3}$ Department of Information Technology and Electrical Engineering, ETH Z\"urich, Switzerland
\AND
\Name{Emin Sadikhov\nametag{$^{4}$}}\\
\addr $^{4}$ School of Computation, Information and Technology, Technical University of Munich, Germany
\AND
\Name{Ender Konukoglu\nametag{$^{5,6,*}$}}\\
\Name{Ertunc Erdil\nametag{$^{6,*}$}}\\
\addr $^{5}$ The LOOP Zurich - Medical Research Center, Zurich, Switzerland \\
\addr $^{6}$ Biomedical Image Computing Group, ETH Z\"urich, Z\"urich, Switzerland\\
\addr $^{*}$ Joint supervision
}

\begin{document}

\maketitle
\thispagestyle{plain}

\begin{abstract}

Accurate delineation of anatomical boundaries is critical in medical image segmentation, yet most segmentation architectures progressively downsample features on a fixed spatial grid and rely on a decoder to recover fine spatial detail. Native Segmentation Vision Transformers (SeNaTra) replace fixed grid-based downsampling with content-adaptive grouping, whose token assignments can be composed to propagate predictions through the feature hierarchy. We investigate this paradigm for medical image segmentation, finding that SeNaTra achieves strong segmentation performance and generalizes effectively across domain shifts, and introduce Med-SeNaTra, a lightweight adaptation that fuses predictions across the grouping hierarchy and replaces fixed patch-to-image interpolation with image-conditioned learned refinement. On brain and abdominal MRI and CT datasets from multiple acquisition domains, evaluated in-domain and zero-shot across sites and modalities, Med-SeNaTra is competitive with or outperforms established convolutional and transformer-based architectures. Code is available at \url{https://github.com/lucadrole/Med-SeNaTra}.

\end{abstract}


\section{Introduction}
\label{sec:intro}
\begin{figure}[t]
    \centering
    \includegraphics[width=0.7\columnwidth]{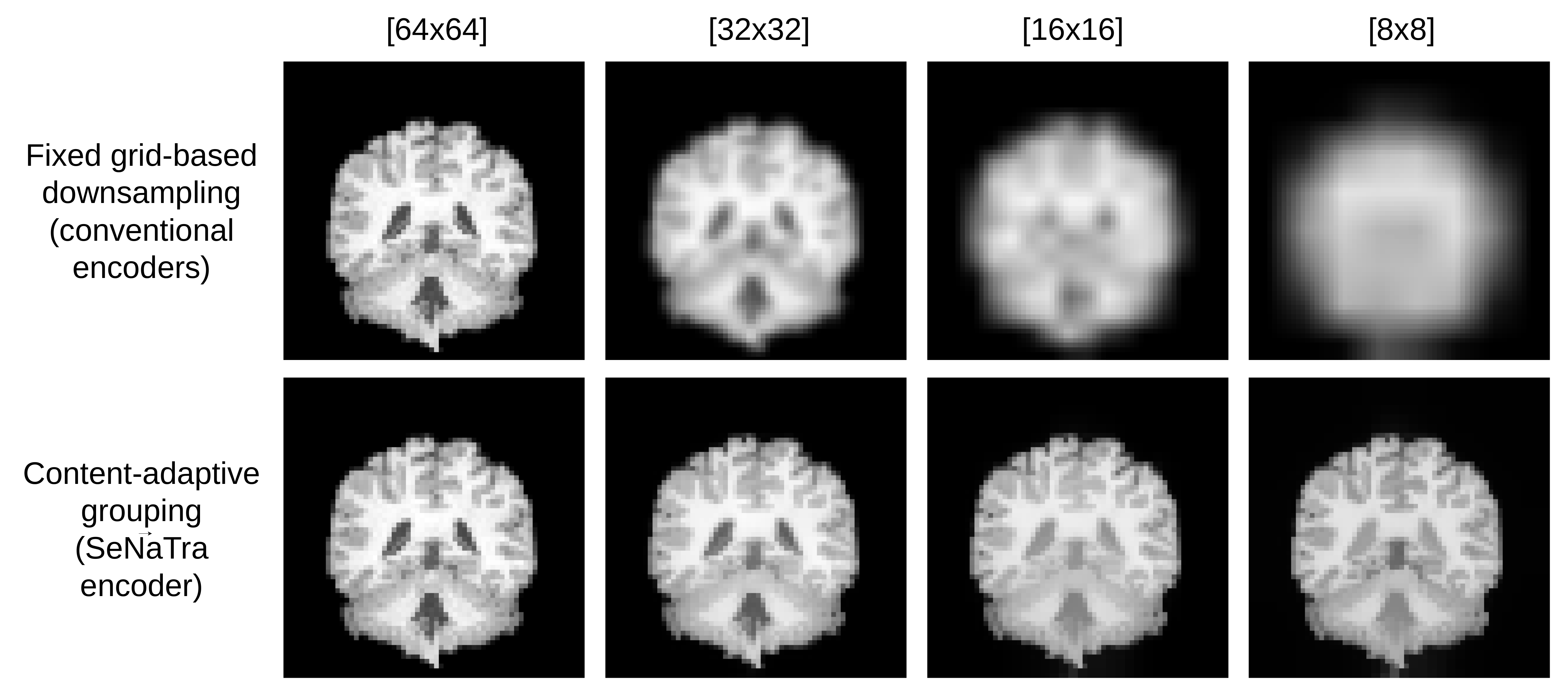}
    \caption{\textbf{Fixed grid-based vs.\ content-adaptive downsampling.} Grid-based downsampling (\emph{top}) ignores image content and mixes information across anatomical boundaries, whereas SeNaTra's learned grouping (\emph{bottom}) preserves structurally coherent regions across resolutions.}
    \label{fig:downsampling}
\end{figure}
Semantic segmentation is a fundamental component of quantitative medical image analysis, supporting applications ranging from tissue volumetry \cite{fischl2002whole} and anatomical measurement to radiotherapy planning \cite{erdur2024deep} and longitudinal disease assessment \cite{wen2023rano2}. In these settings, accurate delineation of anatomical boundaries is particularly important: small spatial errors may have limited impact on region-overlap measures while substantially affecting estimated surfaces, volumes, or distances between structures. Modern medical segmentation methods are predominantly based on encoder-decoder architectures, including convolutional models such as U-Net and nnU-Net \cite{ronneberger2015u,isensee2021nnu} and transformer-based variants such as TransUNet, UNETR, and SwinUNETR \cite{chen2021transunet,hatamizadeh2022unetr,hatamizadeh2021swin}. Despite their architectural differences, these methods generally construct hierarchical representations by progressively reducing spatial resolution through pooling, strided convolutions, or patch merging. Such operations downsample features on a fixed spatial grid, independently of the image content, leaving the decoder responsible for reconstructing fine spatial detail from increasingly coarse representations.

This challenge is compounded by the considerable distribution shifts encountered in medical imaging. Images of the same anatomy can differ substantially across scanners, acquisition sites, protocols, and imaging modalities, leading to changes in contrast, intensity distributions, resolution, and noise characteristics \cite{buch2018quantitative,cekmeceli2024vision}. Consequently, segmentation models that perform well on their training distribution may deteriorate when deployed on unseen data, motivating extensive work on domain adaptation, domain generalization, and test-time adaptation \cite{zhang2020generalizing,dou2019domain,karani2021test}. Most such approaches address robustness through training strategies or adaptation procedures. Comparatively less attention has been paid to whether the spatial representation learned by the encoder itself can provide a useful inductive bias for preserving anatomical structure under changes in image appearance.

Native Segmentation Vision Transformers (SeNaTra) \cite{braso2025native} take a different approach: instead of uniform grid-based downsampling, \emph{spatial grouping layers} learn soft assignments between higher- and lower-resolution tokens according to their feature similarity and spatial proximity. These assignments keep structurally coherent regions grouped throughout the feature hierarchy (\figureref{fig:downsampling}) and can be composed across stages to propagate predictions from deep tokens back toward the input resolution. On natural images, this design yields competitive segmentation behavior, even without pixel-level supervision \cite{braso2025native}. We hypothesize that this structural inductive bias is particularly well suited to medical imaging under domain shift: while image appearance varies substantially across scanners, protocols, sites, and modalities, the underlying anatomical organization remains comparatively stable, so representations that follow coherent anatomical regions rather than fixed spatial partitions may transfer more effectively to unseen domains. Whether content-adaptive grouping provides such benefits for medical image segmentation under cross-site and cross-modality shifts remains unexplored.

In this work, we investigate content-adaptive grouping for robust medical image segmentation. We study a SeNaTra-based segmentation model, finding that it generalizes strongly across imaging domains. However, SeNaTra's native assignment-based upsampling recovers predictions only up to the initial patch grid; the remaining patch-to-pixel mapping uses fixed interpolation, which cannot exploit the image content to refine anatomical boundaries. We therefore introduce \emph{Med-SeNaTra}, a lightweight adaptation that replaces this fixed mapping with image-conditioned learned refinement and fuses predictions from multiple levels of the learned grouping hierarchy.

Our contributions are threefold. (1) We provide the first systematic investigation of SeNaTra-style content-adaptive grouping for medical image segmentation, covering in-domain performance and generalization across sites and modalities. (2) We introduce Med-SeNaTra, a lightweight adaptation that combines the native grouping hierarchy with image-conditioned learned refinement and multi-scale prediction fusion to improve full-resolution anatomical segmentation. (3) We evaluate Med-SeNaTra on brain and abdominal imaging datasets spanning MRI and CT. Med-SeNaTra is competitive with or outperforms convolutional and transformer-based baselines, with particularly strong results under zero-shot distribution shift and on boundary-based metrics.

\section{Native Segmentation Vision Transformer}
\label{sec:senatra}
We first review the Native Segmentation Vision Transformer (SeNaTra) \cite{braso2025native}, which forms the basis of our proposed architecture. Stages $0$ -- $3$ in \figureref{fig:medsenatra} constitute the SeNaTra encoder, a four-stage hierarchical vision backbone that replaces conventional grid-based downsampling with learnable, content-adaptive spatial grouping, implemented through local and dense grouping blocks. Given an input image $I \in\mathbb{R}^{C_{\mathrm{in}}\times H\times W}$, a patch embedding layer extracts non-overlapping $p\times p$ patches, with $p=4$, and projects them into token embeddings that are processed by local self-attention blocks at Stage $0$, producing the representation $S_0\in\mathbb{R}^{N_0\times d_0}$, where $N_0=(H/p)(W/p)$ and $d_0$ denotes the initial embedding dimension. Each subsequent Stage $i$, $i\in\{1,2,3\}$, takes the representation $S_{i-1}$ from the preceding stage as input and produces $S_i\in\mathbb{R}^{N_i\times d_i}$. The grouping layer at the beginning of each stage reduces the spatial token resolution by a factor of two along each dimension, such that $N_i=N_{i-1}/4$, while increasing the embedding dimension as $d_i=2d_{i-1}$. Stages $1$ and $2$ employ local grouping followed by local self-attention blocks, whereas Stage $3$ employs dense grouping followed by dense self-attention blocks.

\subsection{Content-adaptive spatial grouping}

Each grouping layer maps the tokens of $S_{i-1}$ to a reduced set of output tokens $S_i$ through an iterative, differentiable soft clustering procedure in which the output tokens act as group representatives \cite{braso2025native}. The output tokens are initialized from $S_{i-1}$ by a strided convolution and refined over $L=3$ iterations, each of which computes learned affinities between input and output tokens and updates the output tokens by aggregating the input tokens according to the resulting soft assignments. A row-wise softmax over these affinities yields the row-stochastic assignment matrix $A_i^{\mathrm{ups}}\in[0,1]^{N_{i-1}\times N_i}$, whose entry $(A_i^{\mathrm{ups}})_{rj}$ is the probability of assigning input token $r$ in $S_{i-1}$ to output token $j$ in $S_i$. In local grouping, each input token can only be assigned to output tokens within a $3\times3$ neighborhood, which keeps the cost of grouping linear in the number of tokens, whereas dense grouping allows assignments to all output tokens. For a more detailed description of the grouping layer, we refer to \appendixref{app:grouping} and \citet{braso2025native}.

\subsection{Native upsampling}
The row-stochastic assignment matrices $A_i^{\mathrm{ups}}$ obtained during spatial grouping also provide a native mechanism for propagating representations from coarser to finer stages. Since $A_i^{\mathrm{ups}}\in\mathbb{R}^{N_{i-1}\times N_i}$ maps each token in $S_{i-1}$ to a probability distribution over the groups in $S_i$, it can be interpreted as a state transition matrix. Consequently, assignment matrices from consecutive stages can be composed to map representations from Stage $l$ back to an earlier Stage $k$, with $k<l$:
\begin{equation}
    A_{k\leftarrow l}^{\mathrm{ups}}
    =
    A_{k+1}^{\mathrm{ups}}
    A_{k+2}^{\mathrm{ups}}
    \cdots
    A_l^{\mathrm{ups}}
    \in
    \mathbb{R}^{N_k\times N_l}.
    \label{eq:markov_chain}
\end{equation}

A representation $Z_l\in\mathbb{R}^{N_l\times D}$ over the tokens of $S_l$, where $D$ denotes an arbitrary feature dimension, is thus mapped to the resolution of $S_k$ as $Z_k=A_{k\leftarrow l}^{\mathrm{ups}}Z_l$, reusing the assignments learned during downsampling without a separate learned upsampling operation.
\subsection{SeNaTra for segmentation}
For semantic segmentation, the final-stage representation $S_3\in\mathbb{R}^{N_3\times d_3}$
is passed through a lightweight two-layer MLP classifier $h_3(\cdot)$ to obtain per-token class logits $\hat{Y}_3 = h_3(S_3)\in \mathbb{R}^{N_3\times C}$, where $C$ denotes the number of segmentation classes.
Since Stage $3$ uses dense grouping, its tokens can aggregate information from spatially distant regions of the image, allowing the resulting groups to capture non-local semantic structure.
The final-stage logits are propagated through the complete grouping hierarchy to the initial patch-token resolution using the composed assignment matrices of \equationref{eq:markov_chain}, $\hat{Y}^{\mathrm{patch}}_3=A_{0\leftarrow3}^{\mathrm{ups}}\hat{Y}_3\in\mathbb{R}^{N_0\times C}$.
Since $N_0=(H/p)(W/p)$, the resulting logits can be reshaped into a prediction map of size $C\times H/p\times W/p$.

SeNaTra considers two designs for supervised semantic segmentation. In the native configuration (SeNaTra Native), this patch-resolution prediction is interpolated to the input resolution and supervised directly, so dense predictions are obtained without a dedicated segmentation decoder. Alternatively, SeNaTra can serve as the backbone of a Mask2Former (M2F; \citealp{cheng2022masked}) segmentation architecture (SeNaTra+M2F).

During training, SeNaTra additionally supervises an auxiliary two-layer MLP classifier at Stage $2$, whose predictions are propagated to the patch resolution in the same way; it is discarded at inference.

\begin{figure}[ht]
    \centering
    \includegraphics[width=\textwidth]{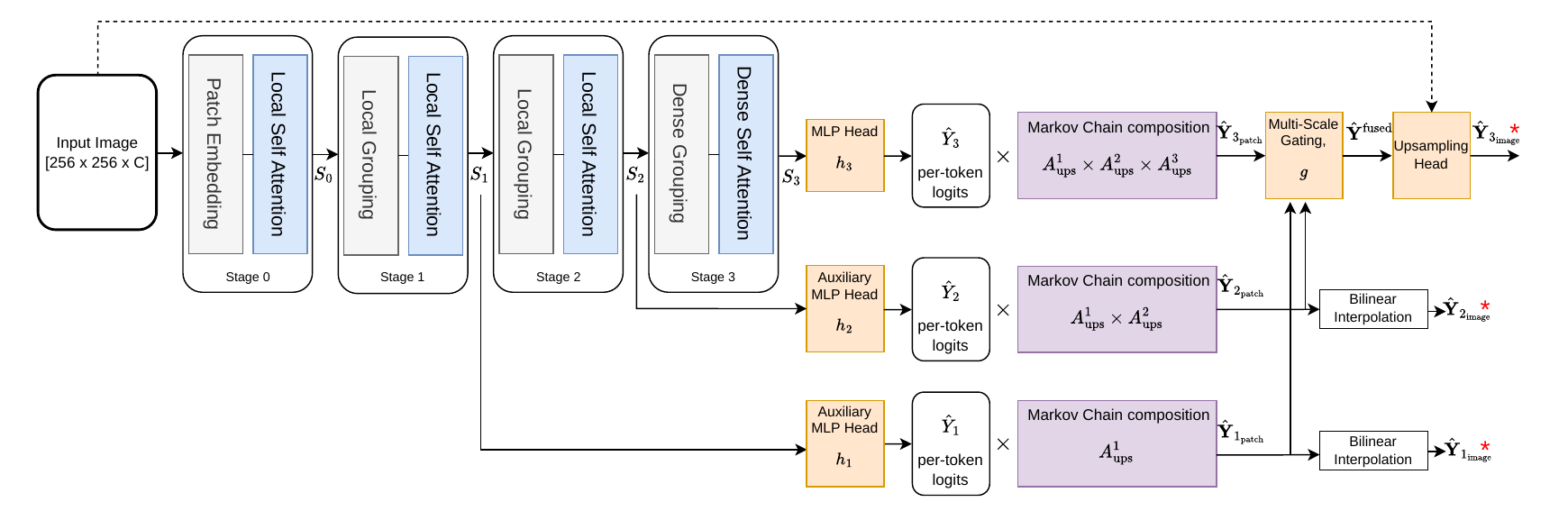}
    \caption{\textbf{Overview of Med-SeNaTra.}
Predictions obtained from the representations $S_1$--$S_3$ are propagated to the common patch resolution using SeNaTra's learned assignment matrices and combined through multi-scale gating. The fused prediction is mapped to image resolution using a learned upsampling head conditioned on the input image. Training losses are applied at the outputs indicated by (\textcolor{red}{*}).}
\label{fig:medsenatra}
\end{figure}

\section{Method}
\label{sec:method}

Med-SeNaTra (\figureref{fig:medsenatra}) extends the SeNaTra segmentation pathway of \sectionref{sec:senatra} with two lightweight components: multi-scale prediction fusion across the grouping hierarchy, and a learned upsampling head that replaces the fixed patch-to-image interpolation.

\paragraph{Multi-scale prediction fusion.}

In addition to the final-stage classifier $h_3(\cdot)$, we attach two-layer MLP classifiers $h_1(\cdot)$ and $h_2(\cdot)$ to $S_1$ and $S_2$, yielding stage-wise logits $\hat{Y}_i = h_i(S_i)\in\mathbb{R}^{N_i\times C}$, $i\in\{1,2,3\}$. Using the native upsampling of \sectionref{sec:senatra}, each prediction is propagated to the common initial patch-token resolution,
\begin{equation}
    \hat{Y}^{\mathrm{patch}}_i = A_{0\leftarrow i}^{\mathrm{ups}}\,\hat{Y}_i = A_1^{\mathrm{ups}}\cdots A_i^{\mathrm{ups}}\,\hat{Y}_i \in\mathbb{R}^{N_0\times C},
\end{equation}
and reshaped into prediction maps $\hat{\mathbf{Y}}^{\mathrm{patch}}_i \in\mathbb{R}^{C\times H/p\times W/p}$.

Earlier-stage predictions derive from finer spatial resolutions, whereas later-stage predictions benefit from larger spatial context; rather than using the intermediate predictions only for auxiliary supervision, we combine all three.

Specifically, the three maps are concatenated along the channel dimension into $\hat{\mathbf{Y}}^{\mathrm{cat}}\in\mathbb{R}^{3C\times H/p\times W/p}$ and passed to a lightweight multi-scale gating module $g(\cdot)$, consisting of two $3\times3$ convolutional layers with batch normalization and GELU activation. The gating module produces three spatial weight maps, one for each stage. Applying a softmax across the scale dimension gives
\begin{equation}
    \mathbf{W}
    =
    \operatorname{softmax}_{\mathrm{scale}}
    \left(
        g(\hat{\mathbf{Y}}^{\mathrm{cat}})
    \right)
    \in
    [0,1]^{3\times H/p\times W/p},
    \label{eq:multiscale_gate}
\end{equation}
such that
$\sum_{i=1}^{3}W_{i,u,v}=1$ at every spatial location $(u,v)$. Note that the second convolution kernel in $g(\cdot)$ is zero-initialized%
, so that $\operatorname{softmax}_{\mathrm{scale}}([0, 0, 0]) = [\tfrac{1}{3}, \tfrac{1}{3}, \tfrac{1}{3}]$ at the start of training produces a uniform average as the default behavior. The fused patch-level logits are then computed as
\begin{equation}
    \hat{\mathbf{Y}}^{\mathrm{fused}}
    =
    \sum_{i=1}^{3}
    \mathbf{W}_i
    \odot
    \hat{\mathbf{Y}}^{\mathrm{patch}}_i
    \in
    \mathbb{R}^{C\times H/p\times W/p},
    \label{eq:multiscale_fusion}
\end{equation}
where $\odot$ denotes element-wise multiplication and each spatial weight map $\mathbf{W}_i$ is broadcast across the class dimension. This allows the relative contribution of predictions from different levels of the grouping hierarchy to vary across the image.

\paragraph{Learned upsampling.}
The fused prediction $\hat{\mathbf{Y}}^{\mathrm{fused}}$ remains defined on the initial patch grid. Instead of relying solely on fixed interpolation for the final patch-to-pixel mapping, we introduce a lightweight learned upsampling head.

The fused logits are interpolated to the input resolution, $\hat{\mathbf{Y}}^{\mathrm{up}}=\mathcal{U}(\hat{\mathbf{Y}}^{\mathrm{fused}})\in\mathbb{R}^{C\times H\times W}$, where $\mathcal{U}(\cdot)$ denotes bilinear interpolation. A convolutional refinement network $r(\cdot)$, consisting of three $3\times3$ convolutional layers with batch normalization and GELU activation followed by a $1\times1$ output convolution, then predicts a residual correction from the interpolated logits and the input image $I\in\mathbb{R}^{C_{\mathrm{in}}\times H\times W}$:
\begin{equation}
    \hat{\mathbf{Y}}^{\mathrm{image}}_3
    =
    \hat{\mathbf{Y}}^{\mathrm{up}}
    +
    r\big([\hat{\mathbf{Y}}^{\mathrm{up}}; I]\big)
    \in
    \mathbb{R}^{C\times H\times W},
\end{equation}
where $[\cdot\,;\cdot]$ denotes channel-wise concatenation. The original image thus provides full-resolution information to the learned patch-to-pixel mapping, while the residual formulation retains the fused prediction as its initial estimate.
The multi-scale gating and the upsampling head remain lightweight, adding approximately $38$K parameters to the model.

\paragraph{Training objective.}
In addition to supervising the final prediction $\hat{\mathbf{Y}}^{\mathrm{image}}_3$, we apply auxiliary supervision to the predictions obtained from $S_1$ and $S_2$. The corresponding patch-level logits $\hat{\mathbf{Y}}^{\mathrm{patch}}_1$ and $\hat{\mathbf{Y}}^{\mathrm{patch}}_2$ are independently interpolated to the image resolution, yielding $\hat{\mathbf{Y}}^{\mathrm{image}}_1$ and $\hat{\mathbf{Y}}^{\mathrm{image}}_2$, respectively, as illustrated in \figureref{fig:medsenatra}. These auxiliary objectives provide direct supervision to intermediate representations and shorter gradient paths to the earlier grouping stages. The overall training objective is

\begin{equation}
\mathcal{L}
=
\tfrac{1}{2}\big[\mathcal{L}_{\mathrm{Dice}}(\hat{\mathbf{Y}}^{\mathrm{image}}_3,Y)+\mathcal{L}_{\mathrm{CE}}(\hat{\mathbf{Y}}^{\mathrm{image}}_3,Y)\big]
+
\lambda_{\mathrm{aux}}\big[\mathcal{L}_{\mathrm{CE}}(\hat{\mathbf{Y}}^{\mathrm{image}}_2,Y)+\mathcal{L}_{\mathrm{CE}}(\hat{\mathbf{Y}}^{\mathrm{image}}_1,Y)\big],
\end{equation}
where $\mathcal{L}_{\mathrm{Dice}}$ and $\mathcal{L}_{\mathrm{CE}}$ denote Dice and cross-entropy losses, respectively, and $\lambda_\mathrm{aux}$ controls the contributions of the auxiliary losses. $Y$ denotes the ground-truth segmentation. We set $\lambda_\mathrm{aux}=2$, selected from $\{0.5, 1, 2\}$ based on the Dice score on the HCP T1w validation set. At inference time, only the fused prediction produced through the multi-scale gating and learned upsampling pathway is retained.

\section{Experiments}
\label{sec:experiments}
We evaluate Med-SeNaTra on 2D brain and abdominal MRI and CT segmentation and compare it with convolutional and transformer-based segmentation architectures. We consider two evaluation regimes: (i) \emph{in-domain} evaluation on held-out data from the training distribution, and (ii) \emph{zero-shot} evaluation on out-of-domain data without target-domain training. The target domains capture both cross-site and cross-modality distribution shifts. We additionally evaluate \emph{few-shot} adaptation using a small number of annotated target-domain volumes, reported in \appendixref{app:full_results}.

\subsection{Datasets}
\paragraph{Brain MRI:}
We use brain MRI data from the Human Connectome Project (HCP) \cite{van2013wu} and the Autism Brain Imaging Data Exchange (ABIDE) \cite{di2014autism}.
HCP provides paired T1-weighted (T1w) and T2-weighted (T2w) scans of the same subjects; HCP T1w serves as the source domain and HCP T2w as a cross-modality target domain.

From ABIDE, T1w volumes from the Caltech (AB-Caltech) and Stanford (AB-Stanford) sites serve as two cross-site target domains, where differences in scanners, acquisition hardware, and imaging protocols shift image appearance despite the shared T1w contrast.
We segment 15 classes obtained with FreeSurfer \cite{fischl2012freesurfer}, listed in \appendixref{app:preprocessing}.

\paragraph{Abdominal MRI and CT:}

We use labeled abdominal MRI and CT data from AMOS22 \cite{ji2022amos}, together with the Liver and Spleen CT datasets from the Medical Segmentation Decathlon (MSD) \cite{antonelli2022medical}. AMOS22 MRI, with 13 foreground anatomical classes, serves as the source domain, while AMOS22 CT, MSD Liver, and MSD Spleen serve as cross-modality target domains, as their organ labels are also represented in AMOS22.

All 2D slices are resized to $256\times256$ pixels; data splits and preprocessing details are provided in \appendixref{app:preprocessing}.

\subsection{Experimental settings}
\paragraph{Brain experiments.}
HCP T1w serves as the source domain in all brain experiments. For \emph{in-domain} evaluation, models are trained independently with three random seeds on the HCP T1w training set and evaluated on the HCP T1w test set. We report performance averaged across the three runs. For \emph{zero-shot} evaluation, the same three source-trained models are evaluated directly on the target-domain test sets without any target-domain adaptation, and their performance is averaged across the three source-training seeds. We report zero-shot results for AB-Caltech and AB-Stanford in the main paper, while the cross-modality HCP T2w scores are provided in \appendixref{app:hcp_t2}.

\paragraph{Abdominal experiments.}
We follow the same training and evaluation protocol as for the brain experiments, with AMOS22 MRI serving as the source domain. In-domain performance is evaluated on the held-out AMOS22 MRI test set, while zero-shot cross-modality generalization is evaluated on AMOS22 CT, MSD Liver, and MSD Spleen.

\paragraph{Evaluation metrics.}
We stack the per-slice predictions and compute evaluation metrics on the resulting 3D volumes. We report the Dice score for region overlap and the $95$th-percentile Hausdorff distance (HD95) for boundary accuracy. We additionally present the average symmetric surface distance (ASD) results in \appendixref{app:full_results}.

\paragraph{Models.}
We describe the configuration of the SeNaTra encoder in \appendixref{app:model_config}. As the official implementation and pretrained weights are not publicly available, we reproduce the ImageNet-1K classification pretraining described in \citet{braso2025native} and use the resulting weights to initialize the encoder. We evaluate Med-SeNaTra both with and without this initialization.
We compare Med-SeNaTra with established convolutional and transformer-based segmentation architectures, all constructing hierarchical representations using conventional grid-based spatial operations. We additionally compare Med-SeNaTra against the two configurations of SeNaTra described in \sectionref{sec:senatra}: SeNaTra Native and SeNaTra+M2F. All methods except nnU-Net use the data augmentation and optimization settings described in \appendixref{app:implementation}. nnU-Net is evaluated using its self-configuring pipeline, which determines its architecture, preprocessing, and training configuration from the dataset. Architectural configurations for all baselines are provided in \appendixref{sec::baselines_config_supp}.

\section{Results and discussion}
\label{sec:res}
\subsection{Brain MRI}
\begin{table}[!t]
\centering
\setlength{\tabcolsep}{2.5pt}
\caption{\textbf{Quantitative results for brain MRI segmentation.} Each cell reports Dice score~$\uparrow$ / HD95 in mm~$\downarrow$. Numbers in parentheses after model names give the parameter count in millions (M); parentheses after metric values give the standard deviation in units of the last digit, e.g., $0.822(2)$ denotes $0.822\pm0.002$ and $(0)$ a standard deviation that rounds to zero. $^*$ denotes models whose backbone is initialized with ImageNet pretraining. Best results are shown in \textbf{bold}, second-best are \underline{underlined}.}
\label{tab:brain}
\begin{tabular}{@{}l r@{/}l r@{/}l r@{/}l@{}}
\toprule
 & \multicolumn{2}{c}{In-dom.} & \multicolumn{4}{c}{Zero-shot} \\
\cmidrule(lr){2-3} \cmidrule(lr){4-7}
Model (\#P) & \multicolumn{2}{c}{HCP T1} & \multicolumn{2}{c}{AB-Caltech} & \multicolumn{2}{c}{AB-Stanford} \\
 & \multicolumn{2}{c}{Dice\,$\uparrow$ / HD95\,$\downarrow$} & \multicolumn{2}{c}{Dice\,$\uparrow$ / HD95\,$\downarrow$} & \multicolumn{2}{c}{Dice\,$\uparrow$ / HD95\,$\downarrow$} \\
\midrule
U-Net (7.9\,M) & 0.808(18) & 1.48(4) & 0.653(22) & 6.30(105) & 0.628(60) & 6.64(98) \\
nnU-Net (58.4\,M) & \textbf{0.869(1)} & \textbf{1.30(1)} & 0.705(3) & 5.34(38) & 0.688(10) & 4.36(43) \\
UNETR (119\,M) & 0.834(2) & 1.43(6) & 0.547(36) & 14.60(218) & 0.630(20) & 7.89(163) \\
UNETR-small (37.7\,M) & 0.829(6) & \underline{1.40(5)} & 0.546(27) & 13.49(249) & 0.595(3) & 10.17(110) \\
TransUNet$^{*}$ (105\,M) & 0.803(2) & 1.47(3) & 0.684(4) & 7.06(105) & 0.686(5) & 4.80(81) \\
TransUNet-small (20.2\,M) & 0.789(14) & 1.70(17) & 0.555(77) & 17.97(321) & 0.657(56) & 6.54(207) \\
SwinUNETR (25.1\,M) & 0.839(3) & 1.46(5) & 0.604(49) & 13.49(180) & 0.687(16) & 4.70(73) \\
\cmidrule(lr){1-7}
SeNaTra Native$^{*}$ (29.5\,M) & 0.822(2) & 1.61(1) & \underline{0.724(3)} & \underline{2.80(10)} & \underline{0.719(3)} & \underline{3.43(20)} \\
SeNaTra+M2F$^{*}$ (48.7\,M) & 0.809(3) & 1.75(4) & 0.703(11) & 3.07(64) & 0.703(9) & 3.58(40) \\
\cmidrule(lr){1-7}
Med-SeNaTra (29.5\,M) & 0.846(1) & 1.43(2) & 0.708(5) & 3.48(18) & 0.713(1) & 4.10(23) \\
Med-SeNaTra$^{*}$ (29.5\,M) & \underline{0.849(0)} & 1.41(1) & \textbf{0.737(4)} & \textbf{2.56(5)} & \textbf{0.733(3)} & \textbf{3.20(6)} \\
\bottomrule
\end{tabular}
\end{table}

We present the quantitative brain MRI segmentation results in \tableref{tab:brain}, with additional ASD results provided in \tableref{tab:brain_supp}. In the in-domain HCP T1w setting, nnU-Net achieves the best performance across all three metrics. Med-SeNaTra remains competitive, achieving the second-highest Dice score of 0.849 and ranking third in HD95, closely behind UNETR-small with lower standard deviation.

The advantage of the SeNaTra-based models becomes more pronounced under zero-shot cross-site distribution shift. SeNaTra Native already achieves the second-best performance across all three metrics on both unseen ABIDE sites, indicating strong generalization of the native grouping-based representation. Med-SeNaTra further improves upon SeNaTra Native, achieving the best Dice, HD95, and ASD on both target domains, with particularly consistent improvements in boundary accuracy. The SeNaTra-based models also show substantially lower variability in the zero-shot surface-distance metrics than most competing architectures, consistent with our hypothesis that content-adaptive grouping provides a useful representation under acquisition shift.

Finally, we observe that removing pretraining results in only a small reduction in in-domain performance, whereas the difference becomes more pronounced under zero-shot settings. Nevertheless, Med-SeNaTra without pretraining remains competitive across all experiments, suggesting that the strong generalization of Med-SeNaTra is not solely attributable to ImageNet-1K initialization.

\subsection{Abdominal MRI and CT}
\begin{table}[!t]
\centering
\setlength{\tabcolsep}{3pt}
\caption{\textbf{Quantitative results for abdominal MRI and CT segmentation.} Notation and highlighting as in \tableref{tab:brain}; standard deviations are omitted for space and reported in \tableref{tab:amos_supp}.}
\label{tab:amos}
\begin{tabular}{@{}l r@{/}l r@{/}l r@{/}l r@{/}l@{}}
\toprule
 & \multicolumn{2}{c}{In-dom.} & \multicolumn{6}{c}{Zero-shot} \\
\cmidrule(lr){2-3} \cmidrule(lr){4-9}
Model & \multicolumn{2}{c}{AMOS MR} & \multicolumn{2}{c}{AMOS CT} & \multicolumn{2}{c}{MSD Liver} & \multicolumn{2}{c}{MSD Spleen} \\
 & \multicolumn{2}{c}{Dice\,$\uparrow$ / HD95\,$\downarrow$} & \multicolumn{2}{c}{Dice\,$\uparrow$ / HD95\,$\downarrow$} & \multicolumn{2}{c}{Dice\,$\uparrow$ / HD95\,$\downarrow$} & \multicolumn{2}{c}{Dice\,$\uparrow$ / HD95\,$\downarrow$} \\
\midrule
U-Net & 0.698 & 24.4 & 0.218 & 178.7 & 0.395 & 174.1 & 0.382 & 167.2 \\
nnU-Net & 0.698 & 17.7 & 0.203 & \underline{136.4} & 0.535 & 214.4 & 0.436 & 156.6 \\
UNETR & 0.674 & 16.3 & 0.123 & 205.7 & 0.312 & 245.4 & 0.384 & 174.0 \\
UNETR-small & 0.667 & 18.0 & 0.137 & 210.8 & 0.289 & 251.8 & 0.353 & 171.3 \\
TransUNet$^{*}$ & \underline{0.744} & 12.1 & \textbf{0.291} & 183.7 & 0.451 & 181.0 & 0.519 & 151.5 \\
TransUNet & 0.716 & 15.1 & \underline{0.261} & 199.0 & 0.361 & 234.8 & 0.445 & 174.3 \\
SwinUNETR & 0.706 & 14.9 & 0.142 & 203.9 & 0.323 & 228.7 & 0.341 & 182.9 \\
\cmidrule(lr){1-9}
SeNaTra Native$^{*}$ & 0.737 & \underline{10.4} & 0.247 & 140.0 & \textbf{0.573} & 192.8 & \textbf{0.627} & 125.1 \\
SeNaTra+M2F$^{*}$ & 0.676 & 12.4 & 0.200 & 136.6 & 0.417 & 231.1 & 0.523 & 141.1 \\
\cmidrule(lr){1-9}
Med-SeNaTra & 0.703 & 12.0 & 0.165 & \textbf{129.3} & \underline{0.548} & \underline{156.3} & \underline{0.581} & \textbf{95.6} \\
Med-SeNaTra$^{*}$ & \textbf{0.761} & \textbf{10.1} & 0.233 & 139.9 & 0.529 & \textbf{152.3} & 0.576 & \underline{124.7} \\
\bottomrule
\end{tabular}
\end{table}

The quantitative results on the abdominal MRI and CT datasets are presented in \tableref{tab:amos}, with additional ASD results provided in \tableref{tab:amos_supp}. In the in-domain AMOS MRI setting, Med-SeNaTra achieves the best performance across all metrics.
Under zero-shot cross-modality generalization, performance varies across target datasets and metrics. SeNaTra-based models are consistently competitive, with SeNaTra Native achieving the best Dice on both external MSD datasets and Med-SeNaTra variants showing particularly strong boundary accuracy.

Under few-shot adaptation, SeNaTra-based models remain competitive with the baselines on both brain and abdominal data; the full results and their analysis are reported in \appendixref{app:full_results}.
\subsection{Ablation results}

We ablate the main components of Med-SeNaTra in \tableref{tab:ablation}. Removing the learned upsampling module causes the largest reduction in Dice in every setting. Removing the image-conditioned input to the upsampling module also consistently degrades both Dice and HD95. Removing multi-scale fusion has only a minor effect on Dice but consistently increases HD95, indicating that fusion mainly improves boundary accuracy. The full Med-SeNaTra achieves the best Dice in two of the three settings and the lowest HD95 in all three. An ablation of the auxiliary-loss weight $\lambda_{\mathrm{aux}}$ is reported in \tableref{tab:ablation_aux_weight}.
\begin{table}[!t]
\centering
\setlength{\tabcolsep}{3pt}
\caption{\textbf{Ablation of the architectural components of Med-SeNaTra on brain MRI segmentation.} Each cell reports Dice score~$\uparrow$ / HD95 in mm~$\downarrow$. Notation and highlighting as in \tableref{tab:brain}. All variants are initialized with ImageNet pretraining ($^*$). Fine-tuning results and ASD are reported in \tableref{tab:ablation_supp}.}
\label{tab:ablation}
\begin{tabular}{@{}l r@{/}l r@{/}l r@{/}l@{}}
\toprule
 & \multicolumn{2}{c}{In-dom.} & \multicolumn{4}{c}{Zero-shot} \\
\cmidrule(lr){2-3} \cmidrule(lr){4-7}
Model & \multicolumn{2}{c}{HCP T1} & \multicolumn{2}{c}{AB-Caltech} & \multicolumn{2}{c}{AB-Stanford} \\
 & \multicolumn{2}{c}{Dice\,$\uparrow$ / HD95\,$\downarrow$} & \multicolumn{2}{c}{Dice\,$\uparrow$ / HD95\,$\downarrow$} & \multicolumn{2}{c}{Dice\,$\uparrow$ / HD95\,$\downarrow$} \\
\midrule
Med-SeNaTra$^{*}$ & \textbf{0.849(0)} & \textbf{1.41(1)} & \textbf{0.737(4)} & \textbf{2.56(5)} & \underline{0.733(3)} & \textbf{3.20(6)} \\
No multi-scale fusion$^{*}$ & 0.846(1) & 1.44(4) & 0.734(2) & 2.65(8) & \textbf{0.738(6)} & 3.36(6) \\
No learned upsampling$^{*}$ & 0.828(1) & 1.60(2) & 0.733(4) & \underline{2.60(5)} & 0.719(3) & 3.53(20) \\
No image concat.$^{*}$ & 0.837(0) & 1.52(2) & \underline{0.736(4)} & 2.69(13) & 0.723(4) & \underline{3.34(7)} \\
\bottomrule
\end{tabular}
\end{table}

\section{Conclusions}
We investigated content-adaptive grouping as an alternative to conventional grid-based hierarchical representations for medical image segmentation. Across brain and abdominal MRI and CT datasets, SeNaTra-based models showed strong segmentation performance across in-domain and zero-shot settings, with particularly strong generalization under cross-site and cross-modality distribution shifts. These findings support our hypothesis that content-adaptive grouping provides a useful structural inductive bias for medical image segmentation, encouraging representations to follow coherent anatomical regions rather than fixed spatial partitions and thereby facilitating transfer across changes in image appearance. Building on this representation, we introduced Med-SeNaTra, which combines predictions across the learned grouping hierarchy and replaces fixed patch-to-image interpolation with image-conditioned learned refinement. Med-SeNaTra performs competitively with or better than established convolutional and transformer-based segmentation architectures, with strong boundary accuracy across diverse evaluation settings. Overall, our results highlight content-adaptive grouping as a promising architectural direction for robust medical image segmentation and motivate its further investigation beyond conventional encoder-decoder designs.

\clearpage
\midlacknowledgments{We acknowledge The LOOP Zurich - Medical Research Center, Zurich, Switzerland, Georg and Berta Schwyzer-Winiker Foundation, and Innovationspool University Zurich Hospital for the financial support for this project.}

\bibliography{main}

\appendix
\section{SeNaTra grouping layer}
\label{app:grouping}
The spatial grouping operation is formulated as an iterative, differentiable clustering procedure in which the output tokens act as group representatives and the input tokens are softly assigned to them \citep{braso2025native}. Consider the grouping operation at Stage $i$, which maps $S_{i-1}$ to $S_i$. The output tokens $S_i$ are first initialized from $S_{i-1}$ using a strided convolution. At each of $L$ refinement iterations, affinities between input and output tokens are computed from learned key and query projections $k(\cdot)$ and $q(\cdot)$:
\begin{equation}
    E_i =
    \tau\, k(S_{i-1})q(S_i)^\top + B_i + M_i,
    \label{eq:app_group_affinity}
\end{equation}
where $\tau$ is a learned temperature, $B_i$ denotes a relative positional bias, and $M_i$ is an $N_{i-1}\times N_i$ locality mask with entries in $\{0,-\infty\}$ that distinguishes local from dense grouping. For dense grouping, all entries of $M_i$ are set to zero, whereas for local grouping, entries corresponding to input--output token pairs outside the $3\times3$ local neighborhood are set to $-\infty$. Row-wise softmax yields the assignment matrix
\begin{equation}
    A_i^{\mathrm{ups}}
    =
    \operatorname{softmax}_{\mathrm{row}}(E_i)
    \in [0,1]^{N_{i-1}\times N_i},
    \label{eq:app_aups}
\end{equation}
such that $\sum_{j=1}^{N_i}(A_i^{\mathrm{ups}})_{rj}=1$ for every input token $r$. Hence, $(A_i^{\mathrm{ups}})_{rj}$ represents the probability of assigning input token $r$ in $S_{i-1}$ to output token $j$ in $S_i$.

To update the output tokens, $A_i^{\mathrm{ups}}$ is renormalized column-wise over the input tokens to obtain $A_i^{\mathrm{down}}$, which aggregates value projections $v(\cdot)$ of the input tokens, $S_i \leftarrow S_i + \operatorname{LN}\big((A_i^{\mathrm{down}})^\top v(S_{i-1})\big)$, where $\operatorname{LN}$ denotes layer normalization, followed by an MLP refinement. Repeating these steps for $L=3$ iterations progressively refines both the assignments and the group representations.

Restricting the assignments to local neighborhoods reduces the complexity of the grouping operation from $\mathcal{O}(LN^2d)$ to $\mathcal{O}(LNd)$ compared with dense grouping, where $N$ and $d$ denote the number of tokens and the embedding dimension \citep{braso2025native}. We refer to \citet{braso2025native} for the complete iterative grouping algorithm.

\section{Data splits and preprocessing}
\label{app:preprocessing}
\paragraph{Data splits.} Source domains are split into training, validation, and test sets. Target domains provide a test set and a pool of annotated volumes from which the few-shot fine-tuning volumes are randomly drawn; since only one (brain) or two (abdominal) volumes are used per fine-tuning run, most of each pool is never used for training. For brain MRI, HCP T1w comprises 20 training, 5 validation, and 20 test volumes. HCP T2w uses the same 20 test subjects for testing, and the T2w scans of the remaining 25 subjects form its fine-tuning pool. AB-Caltech comprises 20 test volumes and a fine-tuning pool of 15 volumes, whereas AB-Stanford is used only for zero-shot evaluation on its 20 test volumes. For abdominal MRI, we select axial AMOS22 MRI volumes, using 21 volumes for training and re-splitting the original validation set into 4 volumes for validation and 9 volumes for in-domain testing. For AMOS22 CT, we use 50 volumes from the original validation set for testing, while volumes from the original training set form the fine-tuning pool. Since MSD Liver additionally contains tumor annotations within the liver, tumor labels are merged with the liver label. For evaluation, we select the 30 MSD Liver volumes containing the fewest tumor pixels to reduce the influence of tumor burden as a confounding factor, and use the same number of test volumes from MSD Spleen.

\paragraph{Brain MRI.} We consider 15 segmentation classes obtained with FreeSurfer \citep{fischl2012freesurfer}: background, cerebellar gray matter, cerebellar white matter, cerebral gray matter, cerebral white matter, thalamus, hippocampus, amygdala, ventricles, caudate, putamen, pallidum, ventral diencephalon (ventral DC), cerebrospinal fluid (CSF), and brain stem. All brain volumes are skull-stripped and corrected for intensity non-uniformity using N4 bias-field correction \citep{tustison2010n4itk}. Intensities are normalized independently for each volume as $x_{\mathrm{norm}}=(x-x_{1\mathrm{p}})/(x_{99\mathrm{p}}-x_{1\mathrm{p}})$, where $x_{i\mathrm{p}}$ denotes the $i$th intensity percentile, followed by clipping to $[0,1]$. The in-plane resolution is $0.7\,\mathrm{mm}$ isotropic; AB-Stanford volumes have a slice spacing of $1.5\,\mathrm{mm}$.

\paragraph{Abdominal MRI and CT.} For abdominal MRI, each volume is cropped to the axis-aligned bounding box of the foreground voxels and resampled to an isotropic in-plane resolution of $1.5\,\mathrm{mm}$ with a slice thickness of $3\,\mathrm{mm}$. Intensities are normalized using the same percentile-based normalization as for brain MRI. For abdominal CT, intensities are clipped to $[-175,250]$ Hounsfield units (HU) to remove outliers and air voxels, and the volumes are resampled to the same spatial resolution as the abdominal MRI data.

\section{Implementation details}

\subsection{SeNaTra encoder configuration}
\label{app:model_config}
We use the smallest SeNaTra architecture, SeNaTra-T \citep{braso2025native}, for all SeNaTra-based models. For the fixed input resolution of $256\times256$ and patch size $p=4$, stages $0$--$3$ operate on token grids of $64\times64$, $32\times32$, $16\times16$, and $8\times8$, respectively, with embedding dimensions $[64,128,256,512]$ and block depths $[3,4,18,5]$. Since the pretrained model expects three-channel inputs, each 2D medical image slice is replicated across the channel dimension.

\subsection{Baselines configuration}
\label{sec::baselines_config_supp}
We report the configurations for the baseline models. We use the MONAI \citep{cardoso2022monai} implementations of U-Net, UNETR, and SwinUNETR, and the official implementation of TransUNet\footnote{\url{github.com/beckschen/transunet}}.
\textbf{U-Net} is based on MONAI's \textit{BasicUNet} model. It consists of an encoder-decoder convolutional U-Net implementation with four downsampling levels. The encoder feature progression is $64 \rightarrow 64 \rightarrow 128 \rightarrow 256 \rightarrow 512$, with each stage applying two consecutive convolution blocks followed by $2{\times}2$ max-pooling. The decoder mirrors this structure, upsampling via transposed convolutions and fusing encoder skip connections at each level. Instance normalization and parametric rectified linear unit (PReLU) activations are used throughout, with no dropout. This model is larger than MONAI's defaults to provide a fairer comparison with SeNaTra in terms of model size.
\textbf{nnU-Net} is configured automatically from the training datasets.
\textbf{SwinUNETR} uses a Swin Transformer V1 encoder with a convolutional neural network (CNN) decoder. The base feature size is 48, scaling as $48 \rightarrow 96 \rightarrow 192 \rightarrow 384 \rightarrow 768$ across stages, with stage depths $[2,2,2,2]$ and attention heads $[3,6,12,24]$. Each stage applies the corresponding number of Swin Transformer blocks with windowed multi-head self-attention. This configuration follows the SwinUNETR defaults \citep{hatamizadeh2021swin}.
\textbf{UNETR} pairs a plain Vision Transformer (ViT) encoder with a convolutional decoder. We evaluate two configurations. The \emph{base} variant follows the original ViT-B dimensions: hidden size 768, MLP dimension 3072 ($4{\times}$ expansion), 12 attention heads (head dimension 64), and a decoder feature size of 32. The \emph{small} variant reduces the encoder to hidden size 384, MLP dimension 1536, and 6 heads while preserving the 64-dimensional head size and $4{\times}$ MLP ratio; the decoder feature size is increased to 48 to match SwinUNETR's decoder width. Both variants use convolutional patch projection, instance normalization, and a dropout rate of 0.1. \textbf{TransUNet} is a hybrid CNN-Transformer architecture that uses a ResNet encoder to extract multi-scale feature maps, which are then tokenized and processed by a ViT encoder and finally decoded. We evaluate two configurations based on the R50-ViT-B/16 variant. The \emph{base} configuration follows the original design: a ResNet-50 stem with layer depths $(3, 4, 9)$, a 12-layer ViT encoder with hidden size 768, MLP dimension 3072, and 12 attention heads (head dimension 64), initialized from the publicly available ImageNet-21k pretraining weights. The \emph{small} variant reduces the ResNet to $(2, 2, 2)$ layers and the transformer to 6 layers with hidden size 384, MLP dimension 1536, and 6 heads, preserving the $4{\times}$ MLP ratio and 64-dimensional heads; this variant is trained from scratch.

\subsection{Training and optimization}
\label{app:implementation}
\paragraph{Data augmentation.}
During training, geometric transformations are applied jointly to images and segmentation masks, consisting of random affine transformations with rotations of up to $\pm10^\circ$, translations of up to $\pm10$ pixels, and scaling factors between $0.9$ and $1.1$. Brain MRI intensity augmentations additionally include random gamma correction and additive Gaussian noise, while abdominal data are augmented with additive Gaussian noise only. These augmentations are applied consistently across all architectures. Elastic deformation with probability $0.5$ is additionally considered for each architecture and retained when it improves in-domain validation Dice.

\paragraph{Optimization.}
Main predictions are supervised with an equally weighted combination of cross-entropy and Dice losses \citep{milletari2016v,isensee2021nnu}.
All SeNaTra-based models additionally employ cross-entropy loss for their auxiliary predictions, weighted by $\lambda_{\mathrm{aux}}=2$. All models except nnU-Net are trained for 300 epochs with the AdamW optimizer \citep{loshchilov2019decoupled}, a peak learning rate of $2.5\times10^{-4}$ with a cosine schedule and a 20-epoch warm-up, weight decay of $0.05$, and a batch size of 32, on a single NVIDIA RTX A6000 GPU. The checkpoint with the highest validation Dice is retained for in-domain and zero-shot evaluation and used to initialize subsequent few-shot adaptation.

\subsection{Few-shot adaptation protocol}
\label{app:fewshot_protocol}
For \emph{one-shot} adaptation on brain MRI, the source model trained with seed 0 is fine-tuned separately on HCP T2w (cross-modality) and AB-Caltech (cross-site) using a single annotated volume randomly sampled from the respective fine-tuning pool (\appendixref{app:preprocessing}). No target-domain validation data are used for fine-tuning or checkpoint selection, and the final-epoch model is evaluated on the target-domain test set. We repeat this with three independently sampled volumes, keeping the source checkpoint fixed, and report the average across the three runs. For abdominal MRI and CT, we follow the same protocol with AMOS22 CT, MSD Liver, and MSD Spleen as target domains and use two randomly sampled annotated target volumes for fine-tuning.
For few-shot adaptation, models are fine-tuned for 250 epochs with a reduced peak learning rate of $2.5\times10^{-5}$, a 5-epoch warm-up, and weight decay of $0.1$.

\section{Additional results}

\subsection{Full results}
\label{app:full_results}
\tableref{tab:brain_supp} and \tableref{tab:amos_supp} report the full results for brain MRI and abdominal MRI/CT across all evaluation regimes, including few-shot adaptation, together with the average symmetric surface distance (ASD). These results are consistent with the HD95 measurements, highlighting how SeNaTra-based models produce higher-quality boundaries across domains and regimes.

\paragraph{Few-shot results.} Models are adapted following the protocol in \appendixref{app:fewshot_protocol}. Under one-shot adaptation (\tableref{tab:brain_supp}), Med-SeNaTra achieves the highest Dice and lowest ASD on HCP T2w, together with the second-lowest HD95. On AB-Caltech, it achieves the second-highest Dice, behind nnU-Net, while remaining competitive in the surface-distance metrics. In the two-shot abdominal setting (\tableref{tab:amos_supp}), no single model dominates: SeNaTra Native and SeNaTra+M2F achieve the best Dice on MSD Spleen and MSD Liver, respectively, and TransUNet$^*$ on AMOS CT, while Med-SeNaTra without pretraining obtains the lowest HD95 on AMOS CT and the second-lowest on MSD Spleen.

\begin{table}
\centering
\caption{\textbf{Quantitative results for brain MRI segmentation (with ASD)}. Parenthesized values report the standard deviation using compact notation, e.g., $0.753(3)$ denotes $0.753\pm0.003$, while $(0)$ indicates that the standard deviation rounds to zero at the reported precision. $^*$ denotes models whose backbone is initialized with ImageNet pretraining. Best results are shown in \textbf{bold} and second-best results are \underline{underlined}.}
\label{tab:brain_supp}
\fitpage{
\begin{tabular}{@{}l c c c c c c@{}}
\toprule
 & \multirow{2}{*}{\#P} & In-dom. & \multicolumn{2}{c}{Zero-shot} & \multicolumn{2}{c}{Fine-tune} \\
\cmidrule(lr){3-3} \cmidrule(lr){4-5} \cmidrule(lr){6-7}
Model & & HCP T1 & AB-Caltech & AB-Stanford & HCP T2 & AB-Caltech \\
\midrule
\multicolumn{7}{c}{\textit{Dice Score $\uparrow$}} \\
\midrule
U-Net & 7.9\,M & 0.808(18) & 0.653(22) & 0.628(60) & 0.753(3) & 0.772(5) \\
nnU-Net & 58.4\,M & \textbf{0.869(1)} & 0.705(3) & 0.688(10) & \underline{0.788(5)} & \textbf{0.839(2)} \\
UNETR & 119\,M & 0.834(2) & 0.547(36) & 0.630(20) & 0.730(15) & 0.794(3) \\
UNETR-small & 37.7\,M & 0.829(6) & 0.546(27) & 0.595(3) & 0.720(15) & 0.792(5) \\
TransUNet$^{*}$ & 105\,M & 0.803(2) & 0.684(4) & 0.686(5) & 0.740(24) & 0.791(7) \\
TransUNet-small & 20.2\,M & 0.789(14) & 0.555(77) & 0.657(56) & 0.621(13) & 0.782(8) \\
SwinUNETR & 25.1\,M & 0.839(3) & 0.604(49) & 0.687(16) & 0.785(7) & 0.811(6) \\
\cmidrule(lr){1-7}
SeNaTra Native$^{*}$ & 29.5\,M & 0.822(2) & \underline{0.724(3)} & \underline{0.719(3)} & 0.766(3) & 0.799(1) \\
SeNaTra+M2F$^{*}$ & 48.7\,M & 0.809(3) & 0.703(11) & 0.703(9) & 0.758(5) & 0.792(2) \\
\cmidrule(lr){1-7}
Med-SeNaTra & 29.5\,M & 0.846(1) & 0.708(5) & 0.713(1) & 0.783(8) & 0.818(2) \\
Med-SeNaTra$^{*}$ & 29.5\,M & \underline{0.849(0)} & \textbf{0.737(4)} & \textbf{0.733(3)} & \textbf{0.801(5)} & \underline{0.823(1)} \\
\midrule\midrule
\multicolumn{7}{c}{\textit{HD95 (mm) $\downarrow$}} \\
\midrule
U-Net & 7.9\,M & 1.481(39) & 6.296(1054) & 6.642(976) & \textbf{2.001(65)} & \textbf{1.779(72)} \\
nnU-Net & 58.4\,M & \textbf{1.300(9)} & 5.344(384) & 4.356(429) & 2.793(246) & \underline{1.783(107)} \\
UNETR & 119\,M & 1.427(64) & 14.604(2179) & 7.889(1626) & 3.347(441) & 2.066(94) \\
UNETR-small & 37.7\,M & \underline{1.398(54)} & 13.493(2491) & 10.168(1099) & 3.330(335) & 2.011(76) \\
TransUNet$^{*}$ & 105\,M & 1.469(31) & 7.057(1054) & 4.801(813) & 8.490(5095) & 1.846(131) \\
TransUNet-small & 20.2\,M & 1.698(171) & 17.971(3207) & 6.538(2075) & 17.093(1157) & 2.089(157) \\
SwinUNETR & 25.1\,M & 1.456(47) & 13.494(1796) & 4.702(726) & 2.169(151) & 1.793(101) \\
\cmidrule(lr){1-7}
SeNaTra Native$^{*}$ & 29.5\,M & 1.611(12) & \underline{2.797(101)} & \underline{3.433(201)} & 2.599(30) & 2.000(96) \\
SeNaTra+M2F$^{*}$ & 48.7\,M & 1.748(42) & 3.066(636) & 3.577(400) & 2.582(100) & 2.180(15) \\
\cmidrule(lr){1-7}
Med-SeNaTra & 29.5\,M & 1.431(20) & 3.478(179) & 4.097(229) & 2.326(95) & 1.860(83) \\
Med-SeNaTra$^{*}$ & 29.5\,M & 1.408(9) & \textbf{2.560(48)} & \textbf{3.198(65)} & \underline{2.059(90)} & 1.808(74) \\
\midrule\midrule
\multicolumn{7}{c}{\textit{ASD (mm) $\downarrow$}} \\
\midrule
U-Net & 7.9\,M & 0.540(38) & 1.343(125) & 1.253(140) & \underline{0.676(29)} & 0.583(24) \\
nnU-Net & 58.4\,M & \textbf{0.382(1)} & 1.235(123) & 1.149(55) & 0.734(36) & \textbf{0.521(31)} \\
UNETR & 119\,M & 0.491(19) & 2.584(354) & 1.455(255) & 0.880(64) & 0.621(10) \\
UNETR-small & 37.7\,M & \underline{0.478(14)} & 2.545(403) & 1.830(148) & 0.879(48) & 0.614(16) \\
TransUNet$^{*}$ & 105\,M & 0.490(5) & 1.238(104) & 1.019(71) & 1.368(561) & 0.600(40) \\
TransUNet-small & 20.2\,M & 0.549(30) & 3.145(721) & 1.206(254) & 2.235(110) & 0.630(26) \\
SwinUNETR & 25.1\,M & 0.499(16) & 2.253(531) & 0.989(34) & 0.693(21) & \underline{0.574(20)} \\
\cmidrule(lr){1-7}
SeNaTra Native$^{*}$ & 29.5\,M & 0.551(3) & \underline{0.878(17)} & \underline{0.909(28)} & 0.812(9) & 0.667(28) \\
SeNaTra+M2F$^{*}$ & 48.7\,M & 0.579(8) & 0.926(51) & 0.967(49) & 0.815(20) & 0.692(25) \\
\cmidrule(lr){1-7}
Med-SeNaTra & 29.5\,M & 0.491(7) & 0.945(7) & 1.169(146) & 0.748(24) & 0.612(28) \\
Med-SeNaTra$^{*}$ & 29.5\,M & 0.486(4) & \textbf{0.833(26)} & \textbf{0.855(21)} & \textbf{0.671(25)} & 0.594(26) \\
\bottomrule
\end{tabular}
}
\end{table}

\begin{table}[t]
\centering
\caption{\textbf{Quantitative results for abdominal MRI and CT segmentation (with ASD)}.
Parenthesized values denote standard deviations using the notation of \tableref{tab:brain}.
$^*$ denotes models whose backbone is initialized with ImageNet pretraining. Best results are shown in \textbf{bold} and second-best results are \underline{underlined}.}
\label{tab:amos_supp}
\fitpage{
\begin{tabular}{@{}l c c c c c c c c@{}}
\toprule
 & \multirow{2}{*}{\#P} & In-dom. & \multicolumn{3}{c}{Zero-shot} & \multicolumn{3}{c}{Fine-tune} \\
\cmidrule(lr){3-3} \cmidrule(lr){4-6} \cmidrule(lr){7-9}
Model & & AMOS MR & AMOS CT & MSD Liver & MSD Spleen & AMOS CT & MSD Liver & MSD Spleen \\
\midrule
\multicolumn{9}{c}{\textit{Dice Score $\uparrow$}} \\
\midrule
U-Net & 7.9\,M & 0.698(35) & 0.218(8) & 0.395(18) & 0.382(28) & 0.212(27) & 0.540(67) & 0.652(95) \\
nnU-Net & 58.4\,M & 0.698(4) & 0.203(10) & 0.535(33) & 0.436(60) & 0.389(75) & 0.747(57) & 0.575(89) \\
UNETR & 119\,M & 0.674(3) & 0.123(10) & 0.312(7) & 0.384(5) & 0.322(46) & 0.705(53) & 0.557(48) \\
UNETR-small & 37.7\,M & 0.667(16) & 0.137(6) & 0.289(10) & 0.353(35) & 0.342(54) & 0.677(62) & 0.595(75) \\
TransUNet$^{*}$ & 105\,M & \underline{0.744(4)} & \textbf{0.291(7)} & 0.451(46) & 0.519(39) & \textbf{0.509(29)} & \underline{0.783(23)} & 0.642(67) \\
TransUNet & 105\,M & 0.716(5) & \underline{0.261(13)} & 0.361(9) & 0.445(30) & 0.441(26) & 0.671(87) & 0.717(31) \\
SwinUNETR & 25.1\,M & 0.706(4) & 0.142(10) & 0.323(25) & 0.341(44) & 0.382(28) & 0.696(44) & 0.501(158) \\
\cmidrule(lr){1-9}
SeNaTra Native$^{*}$ & 29.5\,M & 0.737(1) & 0.247(7) & \textbf{0.573(23)} & \textbf{0.627(59)} & \underline{0.494(42)} & 0.780(43) & \textbf{0.775(31)} \\
SeNaTra+M2F$^{*}$ & 48.7\,M & 0.676(11) & 0.200(12) & 0.417(43) & 0.523(38) & 0.447(34) & \textbf{0.809(24)} & \underline{0.727(67)} \\
\cmidrule(lr){1-9}
Med-SeNaTra & 29.5\,M & 0.703(5) & 0.165(5) & \underline{0.548(6)} & \underline{0.581(30)} & 0.445(26) & 0.710(80) & 0.719(68) \\
Med-SeNaTra$^{*}$ & 29.5\,M & \textbf{0.761(3)} & 0.233(10) & 0.529(25) & 0.576(41) & 0.478(34) & 0.757(79) & 0.718(91) \\
\midrule\midrule
\multicolumn{9}{c}{\textit{HD95 (mm) $\downarrow$}} \\
\midrule
U-Net & 7.9\,M & 24.4(182) & 178.7(39) & 174.1(88) & 167.2(217) & 166.2(530) & 35.7(215) & 50.0(446) \\
nnU-Net & 58.4\,M & 17.7(1) & \underline{136.4(118)} & 214.4(289) & 156.6(419) & 50.3(111) & 46.0(257) & 58.7(105) \\
UNETR & 119\,M & 16.3(10) & 205.7(32) & 245.4(81) & 174.0(81) & 61.2(135) & 50.1(221) & 87.6(271) \\
UNETR-small & 37.7\,M & 18.0(8) & 210.8(62) & 251.8(157) & 171.3(181) & 51.9(59) & 51.0(214) & 78.5(294) \\
TransUNet$^{*}$ & 105\,M & 12.1(14) & 183.7(143) & 181.0(637) & 151.5(133) & 42.2(133) & \textbf{24.2(77)} & 84.3(466) \\
TransUNet & 105\,M & 15.1(7) & 199.0(40) & 234.8(53) & 174.3(49) & 40.5(77) & 40.9(184) & 38.5(199) \\
SwinUNETR & 25.1\,M & 14.9(13) & 203.9(167) & 228.7(50) & 182.9(182) & 42.6(73) & 44.9(167) & 96.7(688) \\
\cmidrule(lr){1-9}
SeNaTra Native$^{*}$ & 29.5\,M & \underline{10.4(2)} & 140.0(81) & 192.8(38) & 125.1(373) & 34.6(152) & 29.1(112) & 33.6(136) \\
SeNaTra+M2F$^{*}$ & 48.7\,M & 12.4(9) & 136.6(82) & 231.1(132) & 141.1(112) & \underline{32.2(135)} & \underline{24.5(112)} & \textbf{24.7(154)} \\
\cmidrule(lr){1-9}
Med-SeNaTra & 29.5\,M & 12.0(2) & \textbf{129.3(84)} & \underline{156.3(215)} & \textbf{95.6(136)} & \textbf{25.5(44)} & 27.0(98) & \underline{29.8(160)} \\
Med-SeNaTra$^{*}$ & 29.5\,M & \textbf{10.1(3)} & 139.9(38) & \textbf{152.3(333)} & \underline{124.7(275)} & 35.6(129) & 25.7(84) & 54.9(278) \\
\midrule\midrule
\multicolumn{9}{c}{\textit{ASD (mm) $\downarrow$}} \\
\midrule
U-Net & 7.9\,M & 4.279(2543) & 40.8(13) & 26.5(27) & 36.9(117) & 40.4(194) & 5.235(1525) & 7.058(6251) \\
nnU-Net & 58.4\,M & 3.786(182) & 42.8(31) & 47.2(109) & 32.0(129) & 15.8(56) & 5.449(1852) & 10.7(64) \\
UNETR & 119\,M & 3.601(161) & 78.5(11) & 63.3(69) & 49.8(52) & 13.9(39) & 6.056(2153) & 12.5(27) \\
UNETR-small & 37.7\,M & 3.819(94) & 74.5(73) & 65.1(135) & 50.2(125) & 11.8(19) & 5.949(1893) & 9.645(3748) \\
TransUNet$^{*}$ & 105\,M & \underline{2.412(139)} & 42.3(67) & 32.4(227) & 33.8(176) & 7.526(1318) & \underline{3.358(636)} & 10.8(50) \\
TransUNet & 105\,M & 2.697(54) & 56.9(13) & 57.8(43) & 56.1(77) & 7.557(1079) & 5.370(1664) & 4.577(1707) \\
SwinUNETR & 25.1\,M & 3.019(178) & 61.4(70) & 53.2(111) & 50.6(70) & 9.235(1400) & 5.115(1050) & 21.6(240) \\
\cmidrule(lr){1-9}
SeNaTra Native$^{*}$ & 29.5\,M & 2.491(55) & 35.7(29) & 29.7(13) & 26.4(175) & \textbf{7.012(2100)} & 3.995(926) & \underline{4.458(1465)} \\
SeNaTra+M2F$^{*}$ & 48.7\,M & 3.102(208) & 36.5(18) & 52.3(90) & 31.5(80) & \underline{7.282(1936)} & \textbf{3.178(492)} & \textbf{4.001(2294)} \\
\cmidrule(lr){1-9}
Med-SeNaTra & 29.5\,M & 2.634(34) & \textbf{33.4(21)} & \textbf{19.3(25)} & \textbf{16.0(36)} & 7.440(1086) & 6.067(2871) & 4.862(2679) \\
Med-SeNaTra$^{*}$ & 29.5\,M & \textbf{2.189(55)} & \underline{35.6(15)} & \underline{20.0(46)} & \underline{22.1(73)} & 7.351(1910) & 4.476(1664) & 8.058(5243) \\
\bottomrule
\end{tabular}
}
\end{table}

\subsection{Zero-shot HCP T2w}
\label{app:hcp_t2}
We include the zero-shot results of models trained on HCP T1w and tested on HCP T2w, reported in \tableref{tab:hcp_t2_zeroshot}. While all models experience strong performance degradation, we note that SeNaTra-based models consistently display stronger resistance to domain shift. Given the high variance in boundary metrics, we do not highlight the best-performing models in \tableref{tab:hcp_t2_zeroshot}.
\begin{table}
\centering
\caption{\textbf{Quantitative results for zero-shot segmentation on HCP T2w.} Parenthesized values denote standard deviations using the notation of \tableref{tab:brain}. $^*$ denotes models whose backbone is initialized with ImageNet pretraining. Given the high variance across models, no results are highlighted.}
\label{tab:hcp_t2_zeroshot}
\begin{tabular}{@{}l c c c c@{}}
\toprule
Model & \#P & Dice Score $\uparrow$ & HD95 (mm) $\downarrow$ & ASD (mm) $\downarrow$ \\
\midrule
U-Net & 7.9\,M & 0.152(6) & 45.574(3647) & 23.200(3169) \\
nnU-Net & 58.4\,M & 0.097(13) & 41.531(4093) & 22.524(4675) \\
UNETR & 119\,M & 0.179(8) & 50.728(4953) & 29.997(4634) \\
UNETR-small & 37.7\,M & 0.184(8) & 48.668(2729) & 26.846(1171) \\
TransUNet$^{*}$ & 105\,M & 0.197(8) & 37.183(3928) & 17.604(3821) \\
TransUNet-small & 20.2\,M & 0.166(13) & 48.519(3918) & 27.016(6701) \\
SwinUNETR & 25.1\,M & 0.174(8) & 42.706(2405) & 22.381(2652) \\
\cmidrule(lr){1-5}
SeNaTra Native$^{*}$ & 29.5\,M & 0.212(3) & 40.471(3876) & 17.902(2646) \\
SeNaTra+M2F$^{*}$ & 48.7\,M & 0.216(14) & 34.489(3714) & 13.956(608) \\
\cmidrule(lr){1-5}
Med-SeNaTra & 29.5\,M & 0.195(4) & 42.083(343) & 19.135(2431) \\
Med-SeNaTra$^{*}$ & 29.5\,M & 0.199(11) & 39.534(3889) & 17.237(4665) \\
\bottomrule
\end{tabular}
\end{table}

\subsection{Ablation results (extended)}
\label{sec::ablation_supp}
We present ablation results complemented with surface-distance metrics in \tableref{tab:ablation_supp}.
While the multi-scale fusion component has minimal effects on Dice measures, our extended results display how this component offers a more visible contribution to the precise delineation of anatomical components.
\begin{table}
\centering
\caption{\textbf{Ablation of the architectural components of Med-SeNaTra on brain MRI segmentation (with HD95 and ASD).}
Parenthesized values denote standard deviations using the notation of \tableref{tab:brain}. All variants are initialized with ImageNet pretraining ($^*$).
Best results are shown in \textbf{bold} and second-best results are \underline{underlined}. Column abbreviations: T1, HCP T1w (in-domain); AB-Ct and AB-St, AB-Caltech and AB-Stanford (zero-shot); T1$\to$T2 and T1$\to$Ct, fine-tuning from HCP T1w to HCP T2w and to AB-Caltech.}
\label{tab:ablation_supp}
\fitwidth{%
\begin{tabular}{@{}l c c c c c@{}}
\toprule
 & In-dom. & \multicolumn{2}{c}{Zero-shot} & \multicolumn{2}{c}{Fine-tune} \\
\cmidrule(lr){2-2} \cmidrule(lr){3-4} \cmidrule(lr){5-6}
Model & T1 & AB-Ct & AB-St & T1$\to$T2 & T1$\to$Ct \\
\midrule
\multicolumn{6}{c}{\textit{Dice Score $\uparrow$}} \\
\midrule
Med-SeNaTra$^{*}$ & \textbf{0.849(0)} & \textbf{0.737(4)} & \underline{0.733(3)} & \textbf{0.801(5)} & \textbf{0.823(1)} \\
No multi-scale fusion$^{*}$ & 0.846(1) & 0.734(2) & \textbf{0.738(6)} & \underline{0.796(4)} & \underline{0.822(1)} \\
No learned upsampling$^{*}$ & 0.828(1) & 0.733(4) & 0.719(3) & 0.784(4) & 0.804(2) \\
No image concat.$^{*}$ & 0.837(0) & \underline{0.736(4)} & 0.723(4) & 0.795(4) & 0.812(1) \\
\midrule
\midrule
\multicolumn{6}{c}{\textit{HD95 (mm) $\downarrow$}} \\
\midrule
Med-SeNaTra$^{*}$ & \textbf{1.408(9)} & \textbf{2.560(48)} & \textbf{3.198(65)} & \underline{2.059(90)} & \textbf{1.808(74)} \\
No multi-scale fusion$^{*}$ & 1.439(37) & 2.650(78) & 3.359(62) & 2.291(179) & \underline{1.838(49)} \\
No learned upsampling$^{*}$ & 1.599(19) & \underline{2.604(51)} & 3.526(203) & 2.177(53) & 1.943(44) \\
No image concat.$^{*}$ & 1.519(17) & 2.693(131) & \underline{3.344(70)} & \textbf{1.980(59)} & 1.865(54) \\
\midrule\midrule
\multicolumn{6}{c}{\textit{ASD (mm) $\downarrow$}} \\
\midrule
Med-SeNaTra$^{*}$ & \textbf{0.486(4)} & \textbf{0.833(26)} & \textbf{0.855(21)} & \underline{0.671(25)} & \textbf{0.594(26)} \\
No multi-scale fusion$^{*}$ & 0.494(8) & 0.856(17) & \underline{0.866(29)} & 0.714(30) & \underline{0.600(18)} \\
No learned upsampling$^{*}$ & 0.541(9) & \underline{0.843(6)} & 0.902(7) & 0.710(14) & 0.645(15) \\
No image concat.$^{*}$ & 0.513(4) & 0.848(29) & 0.899(20) & \textbf{0.660(16)} & 0.625(23) \\
\bottomrule
\end{tabular}%
}
\end{table}

While we did not conduct extensive hyperparameter optimization, we report on the impact of different auxiliary loss weights in \tableref{tab:ablation_aux_weight}. Notably, higher auxiliary loss weights appear to be crucial for fine-tuning. This can be explained by the fact that gradients must pass through the $A_{0\leftarrow3}^{\mathrm{ups}}$ matrix before reaching the backbone weights.
 In the event of an unmitigated domain gap, $A_{0\leftarrow3}^{\mathrm{ups}}$ may be less sparse (less confident assignments in the grouping layer), resulting in a degradation of the error signal, justifying the need for stronger deep supervision provided by the auxiliary heads upon fine-tuning.
\begin{table}
\centering
\caption[Auxiliary loss weight ablation]{Sensitivity of Med-SeNaTra to the auxiliary (deep supervision) loss weight $\lambda_{\mathrm{aux}}$ on MRI brain parcellation (15 classes). $\lambda_{\mathrm{aux}}=2$ is the default setting used in all other experiments. Parenthesized digits give the standard deviation in units of the last decimal place. Column abbreviations: T1, HCP T1w (in-domain); AB-Ct and AB-St, AB-Caltech and AB-Stanford (zero-shot); T1$\to$T2 and T1$\to$Ct, fine-tuning from HCP T1w to HCP T2w and to AB-Caltech.}
\label{tab:ablation_aux_weight}
\fitwidth{%
\begin{tabular}{@{}l c c c c c@{}}
\toprule
 & In-dom. & \multicolumn{2}{c}{Zero-shot} & \multicolumn{2}{c}{Fine-tune} \\
\cmidrule(lr){2-2} \cmidrule(lr){3-4} \cmidrule(lr){5-6}
$\lambda_{\mathrm{aux}}$ & T1 & AB-Ct & AB-St & T1$\to$T2 & T1$\to$Ct \\
\midrule
\multicolumn{6}{c}{\textit{Dice Score $\uparrow$}} \\
\midrule
2 (base) & \textbf{0.849(0)} & \underline{0.737(4)} & \textbf{0.733(3)} & \textbf{0.801(5)} & \textbf{0.823(1)} \\
1 & 0.848(1) & \textbf{0.740(12)} & \underline{0.731(4)} & \underline{0.797(6)} & 0.821(1) \\
0.5 & \textbf{0.849(0)} & 0.734(8) & 0.728(2) & 0.788(5) & \textbf{0.823(2)} \\
\midrule\midrule
\multicolumn{6}{c}{\textit{HD95 (mm) $\downarrow$}} \\
\midrule
2 (base) & \textbf{1.408(9)} & \textbf{2.560(48)} & \underline{3.198(65)} & \textbf{2.059(90)} & \textbf{1.808(74)} \\
1 & 1.420(29) & \underline{2.671(23)} & \textbf{3.190(45)} & \underline{2.195(103)} & 1.822(45) \\
0.5 & \underline{1.417(32)} & 2.829(85) & 3.448(164) & 2.345(31) & \underline{1.819(49)} \\
\midrule\midrule
\multicolumn{6}{c}{\textit{ASD (mm) $\downarrow$}} \\
\midrule
2 (base) & \textbf{0.486(4)} & \underline{0.833(26)} & \underline{0.855(21)} & \textbf{0.671(25)} & \textbf{0.594(26)} \\
1 & 0.488(8) & \textbf{0.831(26)} & \textbf{0.835(30)} & \underline{0.701(29)} & 0.597(23) \\
0.5 & \underline{0.487(9)} & 0.854(19) & 0.865(21) & 0.736(14) & \underline{0.595(19)} \\
\bottomrule
\end{tabular}%
}
\end{table}

\subsection{Qualitative results}
\label{app:qualitative}
\begin{figure}[t]
  \centering
  \includegraphics[width=\textwidth]{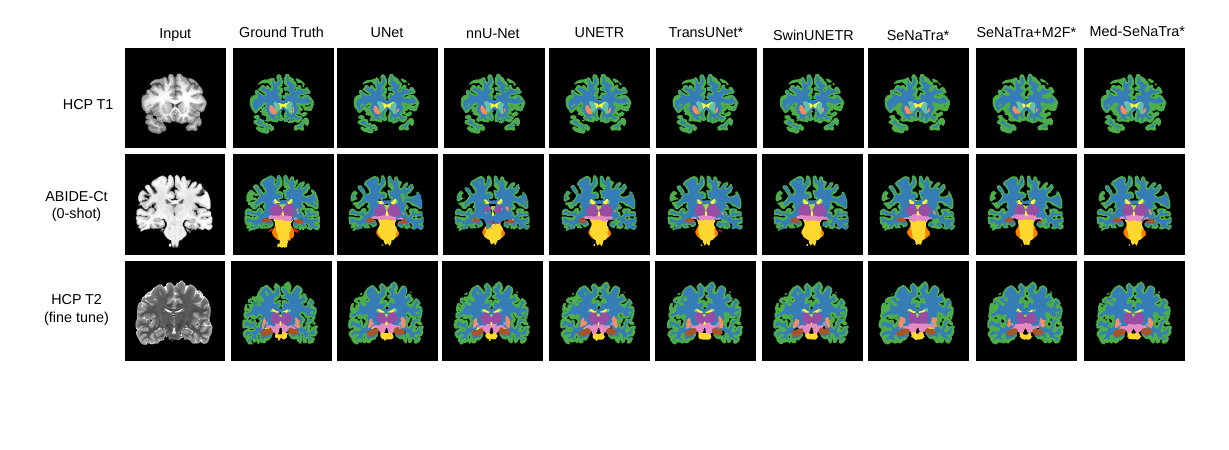}
  \caption{\textbf{Model predictions on brain MRI samples.} * denotes models initialized with ImageNet pretraining. The top row reports results after training on the HCP T1w dataset. The middle row reports the same models tested on AB-Caltech. The bottom row presents results from models fine-tuned with the same HCP T2w volume.}
  \label{fig:res_brain}
\end{figure}

\begin{figure}[t]
  \centering
  \includegraphics[width=\textwidth]{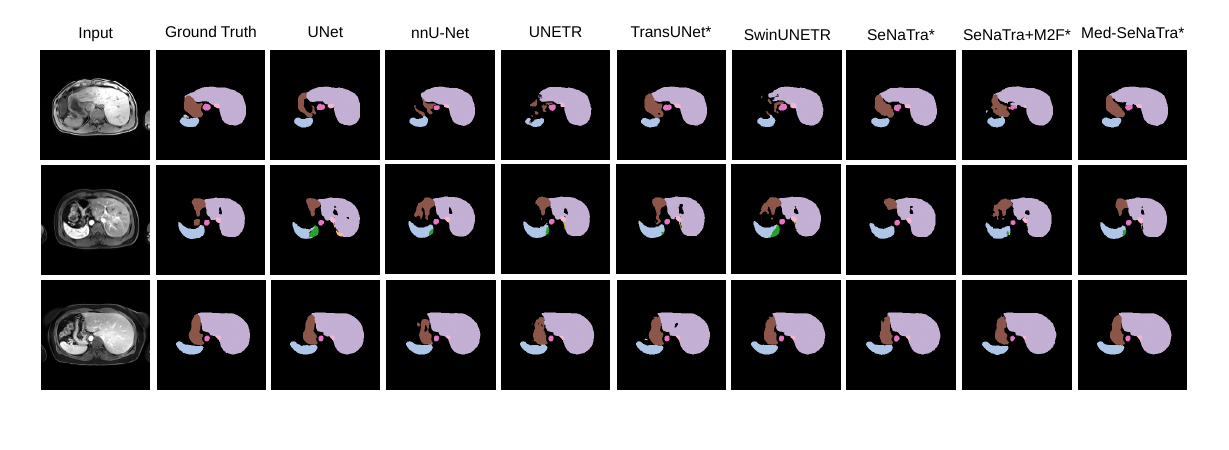}
  \caption{\textbf{Model predictions on AMOS MR samples.} * denotes models initialized with ImageNet pretraining. All models were trained on the AMOS MR training set.}
  \label{fig:res_abd}
\end{figure}

We present sample predictions from the models assessed in the paper. \figureref{fig:res_brain} presents results on multiple regimes (full training, zero-shot, and after fine-tuning). \figureref{fig:res_abd} presents samples from the AMOS MR dataset.

\FloatBarrier

\end{document}